\documentclass[conference]{IEEEtran}
\IEEEoverridecommandlockouts

\usepackage{cite}
\usepackage{amsmath,amssymb,amsfonts}
\usepackage{algorithmic}
\usepackage{graphicx}
\usepackage{textcomp}
\usepackage{xcolor}
\usepackage{booktabs}
\usepackage{url}
\usepackage{algorithm}

\def\BibTeX{{\rm B\kern-.05em{\sc i\kern-.025em b}\kern-.08em
    T\kern-.1667em\lower.7ex\hbox{E}\kern-.125emX}}
\begin{document}

\title{Judge Before You Reuse: Experience Management with Decision Models for LLM Agents}

\newcommand{\preprintauthor}[4]{%
  \begin{minipage}[t]{0.31\textwidth}
    \centering
    {\normalsize #1}\\[-0.2ex]
    \footnotesize\textit{#2}\\
    #3\\
    #4
  \end{minipage}%
}

\author{%
  \begin{tabular}{@{}ccc@{}}
    \preprintauthor{Haoting Zhang}{Amazon}{Bellevue, WA, USA}{htizhang@amazon.com}
    & \preprintauthor{Te Xu}{Amazon}{Bellevue, WA, USA}{xutete@amazon.com}
    & \preprintauthor{Heng-Yu Lee}{University of Illinois Urbana-Champaign}{Urbana, IL, USA}{hengyuli901229@gmail.com}
    \\
    \noalign{\vskip 5pt}
    \preprintauthor{Jun Xiao}{Amazon}{Bellevue, WA, USA}{juxia@amazon.com}
    & \preprintauthor{Niranjan Uma Naresh}{Amazon}{Bellevue, WA, USA}{niumanar@amazon.com}
    & \preprintauthor{Yunduan Lin}{The Chinese University of Hong Kong}{Hong Kong, China}{yunduanlin@cuhk.edu.hk}
  \end{tabular}%
  \thanks{Corresponding author: Yunduan Lin.}%
}

\IEEEaftertitletext{\noindent{\footnotesize\itshape This work has been submitted to the IEEE for possible publication. Copyright may be transferred without notice, after which this version may no longer be accessible.\par}\vspace{0.25\baselineskip}}
\maketitle

\begin{abstract}
An agent built on a large language model (LLM) that runs recurring tasks accumulates a history of completed attempts, each checked by a verifier to get the feedback. Reusing this history requires two judgments: which earlier steps apply to a new task, and whether the records support them. We propose the Experience Management Agent (EMA), a separate component that turns the history into a short package of cited advice for each task. The agent that executes the task stays unchanged. Inside EMA, a generative LLM writes the advice, and a decision model answers predefined questions about relevance and support with answer probabilities. EMA helped most when prior attempts were closely related to the current task. Because EMA judges applicability, its advice keeps improving as the history grows, where retrieval by similarity does not. A small package for each task also costs far less than a memory that the agent carries into every task. Practice on failed tasks improves the package further.
\end{abstract}


\section{Introduction}
\label{sec:introduction}

Large language model (LLM) agents increasingly run recurring tasks, in which an automatic verifier, such as a test suite, checks each output. Such an agent accumulates a history of passing and failing attempts, each with the verifier's feedback. A failed run can reveal an output format that the verifier checks but the instruction omits. Other runs may come from unrelated tasks or fail because of an environment error. Even a passing run may hard-code the expected answer. Agents tend to follow similar past executions, even misleading ones~\cite{xiong2026memory}. Reuse therefore requires judging whether an earlier step applies to the current task and whether the records support it.

\begin{figure}[t]
\centering
\includegraphics[width=0.95\columnwidth]{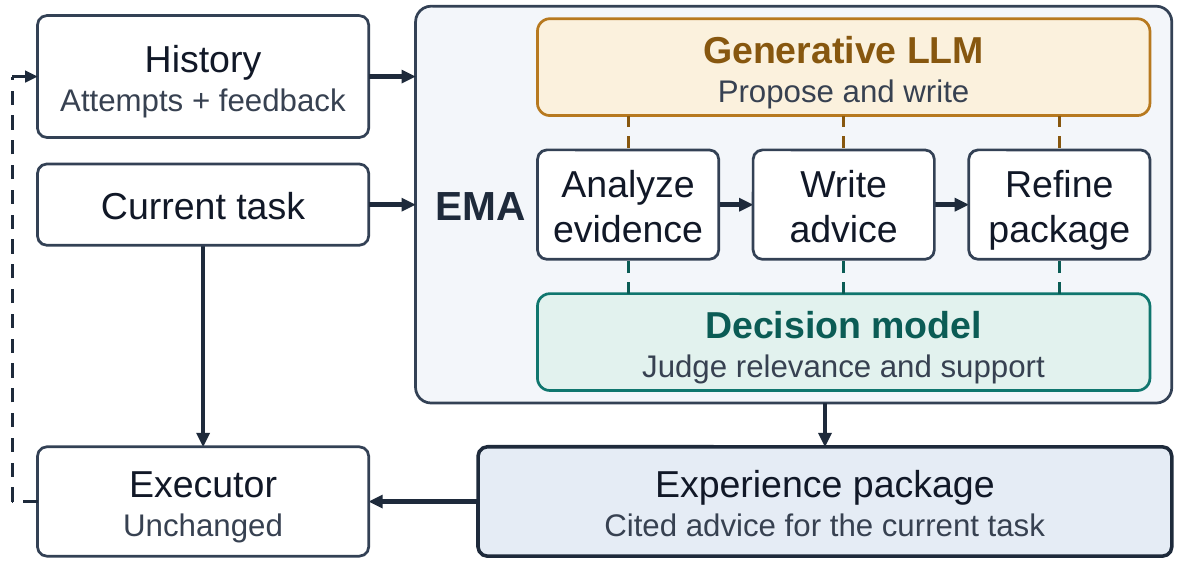}
\caption{EMA builds the experience package $C_t$ from the current task $x_t$ and the history $\mathcal{H}_t$. Each completed attempt joins the history (dashed).}
\label{fig:overview}
\end{figure}

In this work, we treat experience management as a separate component of the agent's architecture. The Experience Management Agent (EMA) sits between the history and the executor (Fig.~\ref{fig:overview}). The executor is the agent that carries out each task, and its model, tools, and instructions stay unchanged for runtime stability and safety. For each task, EMA builds an experience package: a short set of advice items, each citing the history excerpts that support it. Because the package is text in the executor's prompt, EMA can serve different executors. Inside EMA, a generative LLM proposes and writes, and a decision model answers predefined questions with a probability for each allowed answer. Decision models exist as hosted services, such as Jev\footnote{\url{https://typesafe.ai/blog/introducing-system-one-models-and-jev}}, and as open-weight models, such as Strands Decider~\cite{strandsdecider2026}.

Earlier work stores an agent's experience without changing model weights. Reflexion~\cite{shinn2023reflexion} stores reflections on failed trials, and ExpeL~\cite{zhao2024expel} extracts insights from past trajectories. CALM~\cite{li2026calm} abstracts precondition-effect structure from successful executions into a causal library for new tasks. ReasoningBank~\cite{ouyang2025reasoningbank} distills reasoning strategies, and Agent Workflow Memory (AWM)~\cite{wang2024awm} induces reusable workflows. Agentic Context Engineering (ACE)~\cite{zhang2026ace} grows a playbook, a list of strategies that it adds to every task, through reflection and curation. \mbox{Compagnucci} et al.~\cite{compagnucci2026agentic} add LLM agents beside a federated learning system to reconfigure its architectural patterns from run metrics. EMA likewise acts on run records but manages the executor's experience. It builds a new package for each task, and a decision model judges applicability and support. EMA is a research prototype and is not a live production system for our organization.

\section{Method}
\label{sec:method}

\subsection{Problem and Roles}
\label{sec:roles}

Consider a current task $t$, whose instruction and input files we denote by $x_t$. Its verifier decides whether an output passes and reports the checks that fail. Before the executor attempts $x_t$, EMA reads the history $\mathcal{H}_t$ of attempts completed before task $t$. Each attempt is a finished executor run on a task, recorded with the task's instruction, the executor's steps, and the verifier's feedback. The history can hold several attempts at one task, including earlier attempts at the current task. EMA returns the experience package
\begin{equation}
C_t = \mathrm{EMA}(x_t, \mathcal{H}_t),
\label{eq:package}
\end{equation}
a set of advice items for $x_t$, each citing the excerpts of $\mathcal{H}_t$ that support it. The executor receives the pair $(x_t, C_t)$ and no raw record of $\mathcal{H}_t$. After the executor finishes, its attempt can join the history of later tasks.

Building $C_t$ is a selection problem. The evidence that applies to $x_t$ is spread across many attempts and mixed with unrelated or misleading records. For example, a passing attempt can hard-code the expected output of its own task, and its steps then mislead on any other task. An LLM that summarizes such a history and then assesses its own summary grades its own claims. This motivates us to separate proposing from judging. The generative LLM does the open-ended work: it proposes what a passing output of $x_t$ must satisfy, and it writes the advice. The decision model does the judging: it answers a predefined question about a piece of evidence with a probability for each allowed answer. For example, the support question asks whether the excerpts that an advice item cites justify the item. EMA ranks and thresholds the answer probabilities and counts how many attempts support each claim. EMA records every question and answer, so each item in the package can be traced to the judgments that admitted it.

\subsection{Building the Experience Package}
\label{sec:mechanism}

EMA builds $C_t$ in three steps, shown as the stages in Fig.~\ref{fig:overview} and listed in Algorithm~\ref{alg:ema}.

\begin{algorithm}[t]
\caption{Building the Experience Package}
\label{alg:ema}
\begin{algorithmic}[1]
\REQUIRE current task $x_t$ and history $\mathcal{H}_t$
\ENSURE experience package $C_t$
\item[] \textit{Roles:} generative LLM $G$ writes, decision model $D$ judges
\item[] \textit{Step 1: Analyze evidence}
\STATE $\mathcal{R} \gets$ attempts in $\mathcal{H}_t$ that $D$ judges related to $x_t$
\STATE $\mathcal{T} \gets$ the attempts of some related tasks, held out from $G$
\STATE $G$ writes requirements from $x_t$ and from recurring failures in $\mathcal{R} \setminus \mathcal{T}$
\STATE $G$ proposes hidden checks that cite failures in $\mathcal{R} \setminus \mathcal{T}$
\STATE $D$ keeps checks tested in cited, not unrelated, failures
\WHILE{the pattern search continues}
\STATE $G$ proposes code patterns after seeing earlier results
\STATE $D$ marks each pattern from the code alone
\STATE compare passing and failing attempts of the same task
\ENDWHILE
\STATE keep patterns whose association with passing holds on $\mathcal{T}$
\item[] \textit{Step 2: Write advice}
\STATE $G$ writes advice items that cite excerpts of the evidence
\STATE $D$ drops items that fail the support question
\STATE label each kept item with its evidence basis
\item[] \textit{Step 3: Refine package}
\STATE $G$ removes, adds, or restores items
\STATE label restored items \emph{Unverified}
\RETURN $C_t$
\end{algorithmic}
\end{algorithm}

\textbf{Analyze evidence.} EMA first finds the attempts that bear on $x_t$. The decision model judges how closely each attempt relates to $x_t$, and EMA ranks the history by this judgment. We call the top-ranked attempts related attempts. The LLM then writes the requirements of $x_t$, which are the properties that a passing output must have. It derives them from the instruction and from the checks that fail repeatedly in related attempts. Some requirements are hidden checks: properties that the verifier tests but the instruction omits, such as an exact number format. Each proposed hidden check cites the failed attempts that reveal it. The check becomes a requirement when the decision model finds the verifier testing it in these cited failures and not in unrelated attempts. A check that also fails across unrelated tasks more likely reflects a general error, such as an environment fault, than a requirement of $x_t$.

The LLM also proposes code patterns, properties of one step's code, such as writing the output to the required path. A pattern makes useful advice when the attempts that show it pass more often. The decision model marks each pattern from the code alone, so the mark does not reflect the outcome. EMA then compares passing and failing attempts of the same task, so that differences in difficulty between tasks do not drive the comparison. Because the LLM proposes new patterns after it sees how earlier ones performed, a pattern can fit the searched attempts by chance. EMA therefore holds out some related tasks before the search and keeps a pattern when its association with passing also holds on them.

\textbf{Write advice.} For each requirement, the LLM writes short advice items that cite excerpts of the evidence. The decision model screens each item with the support question and drops items whose citations do not justify them. For example, an item that tells the executor to round totals to two decimals passes when its cited failures show the verifier rejecting unrounded totals. EMA labels each kept item with its evidence basis, which is either a pattern confirmed on held-out tasks or support by cited excerpts. The executor can then weigh each item by its evidence. The package thus lists the requirements of $x_t$, each with its advice items, citations, and labels.

\textbf{Refine package.} Some problems appear across items, such as two items that disagree or a recurring failure that no item covers. The LLM repairs the package by removing, adding, or restoring items. Added items pass the same screening. During revision, the LLM can restore a rejected item and label it \emph{Unverified}.

\textbf{Self-improvement.} As an optional extension, EMA improves a package through practice. Before a task, the LLM revises the package once without seeing any run. It corrects or removes advice that would mislead this task, adds a missing step, or makes a step easier to notice. It does not write answers, and it says how to obtain a needed value instead of stating it. After a failed attempt, the LLM diagnoses the failed run from its steps and verifier feedback and revises that task's package. The executor then retries the task until it passes or reaches a retry limit. A passing retry joins the history next to the failed attempt before EMA builds the next package, so later related tasks can cite it.

\section{Experiments}
\label{sec:experiments}

We evaluate EMA on two public benchmarks with different executors. On SkillFlow, we vary the size and composition of the history. On AppWorld, we let the history grow as the executor completes successive tasks. In both, EMA uses Claude Sonnet 5 as the generative LLM and Strands Decider 12B v2 as the decision model.

\subsection{SkillFlow}
\label{sec:skillflow}

SkillFlow~\cite{zhang2026skillflow} has 166 tasks in 20 workflow families, such as auditing distribution centers and planning production capacity. Tasks in one family share a workflow, and each task's test suite is its verifier. The executor is Claude Code 2.1.220 with Claude Sonnet 4.6, in a fresh container per run. We draw histories from a bank of 2,168 earlier attempts by the same executor on 118 tasks. We evaluate 20 target tasks from 10 families, with a history of 100 attempts for each target. Three conditions vary how closely the history relates to the target. In (a), the history holds attempts at the target, at its sibling tasks in the same family, and at other families. In (b), attempts at other families replace those at the target, and we remove sibling attempts that carry the target's files or text. In (c), all 100 attempts come from other workflow families. Condition (b) reflects a common case in practice: a new task with siblings in the history but no attempts of its own. Three arms differ in what the executor receives. The no-experience arm gives it $x_t$, raw history adds read access to $\mathcal{H}_t$, and EMA adds $C_t$ instead.

\begin{table}[t]
\caption{SkillFlow Results}
\label{tab:skillflow}
\centering
\footnotesize
\setlength{\tabcolsep}{5pt}
\textit{(A) Histories of 100 attempts}\par\vspace{2pt}
\begin{tabular}{@{}lccc@{}}
\toprule
Arm & Success (\%) & Gain (pp) & Cost per solved (\$) \\
\midrule
No experience & 17 [5, 31] & & 2.89 \\
\addlinespace
\multicolumn{4}{@{}l}{\emph{(a) With target attempts}} \\
\quad Raw history & 44 [30, 59] & & 1.46 \\
\quad EMA & 86 [70, 98] & \textbf{+42} [25, 57] & 0.94$^{\dagger}$ \\
\addlinespace
\multicolumn{4}{@{}l}{\emph{(b) Without target attempts}} \\
\quad Raw history & 26 [14, 38] & & 2.42 \\
\quad EMA & 52 [30, 72] & \textbf{+26} [10, 42] & 1.99 \\
\addlinespace
\multicolumn{4}{@{}l}{\emph{(c) Other families}} \\
\quad Raw history & 21 [7, 36] & & 2.73 \\
\quad EMA & 29 [13, 46] & +8 [$-4$, 22] & 2.46 \\
\bottomrule
\end{tabular}
\par\vspace{6pt}
\textit{(B) Success (\%) as the history grows}\par\vspace{2pt}
\begin{tabular}{@{}lrrrr@{}}
\toprule
History size $N$ & 10 & 100 & 500 & 1,000 \\
\midrule
EMA & 33.3 & 68.3 & 80.0 & 88.3 \\
RAG, $k=2$ & 30.0 & 30.0 & 30.0 & 21.7 \\
RAG, $k=16$ & -- & 65.0 & -- & 55.0 \\
\bottomrule
\end{tabular}
\par\vspace{3pt}
\parbox{\columnwidth}{\scriptsize Both panels use the same 20 targets. In (A), each arm has five runs on each target per condition, and the no-experience runs serve all three conditions. Brackets give 95\% intervals from a bootstrap over targets. Gain is EMA's paired difference from raw history in percentage points (pp), in bold when its interval excludes zero. Cost per solved task divides executor and generative-LLM costs by passes. $^{\dagger}$Paired difference from raw history: $-0.52$ [$-1.18$, $-0.09$]. In (B), $N$ counts the earlier attempts in the history. EMA and RAG with $k=2$ use three runs per target. RAG with $k=16$, a sensitivity check, uses one run per target at two sizes. At $N=1{,}000$, EMA leads it by 33 points (95\% confidence interval 15 to 53).}
\end{table}

\begin{table*}[t]
\caption{AppWorld Results on the 168 Test-Normal Tasks}
\label{tab:appworld}
\centering
\footnotesize
\setlength{\tabcolsep}{4.5pt}
\begin{tabular}{@{}lrlrrlrrrr@{}}
\toprule
& \multicolumn{4}{c}{Success (\%)} & & \multicolumn{2}{c}{Cost per task (\$)} & & \\
\cmidrule(lr){2-5}\cmidrule(lr){7-8}
Method & All & 95\% CI & First & Later & Diff.\ from EMA (pp) & Executor & Total & Executor time (s) & Context (K chars) \\
\midrule
No experience & 59.5 & [50.0, 69.0] & 57.1 & 60.7 & $-12.5$ [$-20.8$, $-4.2$] & 0.025 & 0.025 & 56 & 0 \\
ReasoningBank & 60.7 & [50.0, 71.4] & 60.7 & 60.7 & $-11.3$ [$-21.4$, $-1.2$] & 0.025 & 0.077 & 59 & 1.8 \\
AWM & 64.3 & [53.0, 75.0] & 57.1 & 67.9 & $-7.7$ [$-17.9$, 2.4] & 0.028 & 0.066 & 60 & 4.9 \\
ACE & 74.4 & [65.5, 82.7] & \textbf{76.8} & 73.2 & $+2.4$ [$-6.5$, 11.3] & 0.361 & 1.578 & 206 & 399.4 \\
EMA & 72.0 & [61.9, 81.5] & 64.3 & 75.9 & -- & 0.040 & 0.266 & 32 & 14.5 \\
EMA+SI & \textbf{79.8} & [71.4, 87.5] & 67.9 & \textbf{85.7} & $+7.7$ [1.2, 14.9] & 0.039 & 0.327 & 29 & 15.0 \\
\bottomrule
\end{tabular}
\par\vspace{3pt}
\parbox{\textwidth}{\scriptsize Each method streams the 168 tasks once. A first variant opens its scenario in the stream, and later variants follow it. Brackets give 95\% bootstrap intervals over scenarios, and differences from EMA are paired, in percentage points (pp). Bold marks the highest success rate in each column. Executor cost and time are means per scored run. Total cost adds the method's LLM calls and, for EMA+SI, its retries. The self-hosted decision model is not billed. Context is the text added to the executor's prompt.}
\end{table*}

The results suggest that EMA's advantage follows how closely the history relates to the target (Table~\ref{tab:skillflow}, panel~A). Earlier attempts at the target hold its hidden checks and working steps. EMA turns them into advice that most runs can follow, and runs with the package also cost less. Cost per solved task includes the LLM calls used to build the package. The cost per solved task divides all costs by the number of passes, and it falls even after the build cost. Sibling tasks still share requirements with the target. EMA extracts and cites these requirements, whereas raw history leaves the executor to find them among unrelated attempts. Other families share little with the target, and EMA's gain there is small. Raw history helps less than EMA in every condition, consistent with agents' tendency to follow similar but misleading executions~\cite{xiong2026memory}.

We next grow the history from 10 to 1,000 attempts. Each larger history contains the smaller ones, so the comparison isolates the effect of size. We compare EMA with naive retrieval-augmented generation (RAG)~\cite{lewis2020rag}. RAG retrieves the $k$ chunks of earlier runs that are most similar to the current instruction and passes them verbatim to the same executor. Our RAG uses LlamaIndex's default retriever over Cohere Embed v4 embeddings. EMA turns a larger history into better packages, while RAG does not improve with it (Table~\ref{tab:skillflow}, panel~B). Similarity to the instruction does not test applicability, and a larger history holds more runs that resemble the task without applying to it. For EMA, a larger history holds more related attempts, more failures that reveal hidden checks, and more tasks on which to confirm patterns. Retrieving more chunks helps RAG at a moderate history size, but EMA keeps its lead at the largest one.

\subsection{AppWorld}
\label{sec:appworld}

AppWorld~\cite{trivedi2024appworld} has nine everyday apps with 457 application programming interfaces (APIs). The executor, AppWorld's ReAct code agent with Qwen3-235B-A22B-2507, writes Python code that calls these APIs, and state-based unit tests are the verifier. The 168 tasks of the test-normal split form 56 scenarios, and each scenario has three variants with the same goal and different details. We arrange the scenarios in four streams of 14, in which the three variants of each scenario run in a row. The first variant of a scenario thus has no sibling in the history, while its two later variants follow their siblings. Every method starts from the same warm-up history of 294 runs on the training and development splits and then adds the stream's earlier runs. We score the first run of each task. We compare EMA with ReasoningBank~\cite{ouyang2025reasoningbank}, AWM~\cite{wang2024awm}, and ACE~\cite{zhang2026ace}, each initialized and updated by its own design with Claude Sonnet 5 in its LLM roles. Unlike EMA, these baselines do not see the verifier's pass or fail results. Each EMA package also carries the code of a passing earlier variant of the same scenario, or else of a passing task on the same app. EMA with self-improvement (EMA+SI) adds up to two unscored retries per failed task.

EMA gains most where the stream already holds related attempts (Table~\ref{tab:appworld}). On a scenario's first variant, no sibling is in the history yet, and ACE's broad playbook is stronger. On later variants, EMA's package draws on the passing sibling, and EMA moves slightly ahead of ACE. The two designs thus suit different regimes. A broad playbook helps when no related attempt exists, and a package for the task helps once related attempts accumulate. ReasoningBank and AWM add little over no experience. Without the verifier's results, both rely on their own judgment of which past runs succeeded. Both also store general strategies or workflows that the executor must match to the task. The two designs also differ in cost. ACE adds its whole playbook to every task and updates it after each one. The executor therefore reads a long context, and each update needs further LLM calls. EMA's package is small and specific to the task. Its executor runs are shorter than those of every baseline, including runs without experience. This suggests that the package replaces part of the executor's exploration of the apps. Self-improvement adds most on later variants, which can draw on the passing retries of their siblings.

\section{Conclusion}
\label{sec:conclusion}

We propose the Experience Management Agent (EMA), which places experience management in a separate component of the agent's architecture. It turns previously completed attempts into cited advice for each new task and leaves the executor unchanged. EMA combines a generative LLM with a fast, cost-effective decision model. In our experiments, EMA's gains followed the relatedness of the history and grew with its size. They came at a small fraction of the cost of carrying a whole playbook into every task. The results also suggest how to combine memory designs: broad strategies for tasks without related history, and judged, task-specific advice once related attempts accumulate. Future work can test EMA where requirements change over time and related history becomes outdated. It can also measure how the choice and calibration of the decision model affect the advice. The proposed method is a research prototype and is not a live production system for our organization.

\bibliographystyle{IEEEtran}
\bibliography{references}

\end{document}